\documentclass[11pt,a4paper]{article}

\usepackage[utf8]{inputenc}
\usepackage[T1]{fontenc}
\usepackage{lmodern}
\usepackage{microtype}
\usepackage[margin=2.5cm]{geometry}
\usepackage{amsmath}
\usepackage{booktabs}
\usepackage{tabularx}
\usepackage{multirow}
\usepackage{graphicx}
\usepackage{xcolor}
\usepackage{caption}
\usepackage{enumitem}
\usepackage{algorithm}
\usepackage{algpseudocode}
\usepackage{tikz}
\usetikzlibrary{positioning,arrows.meta,shapes.geometric,fit,calc}
\usepackage{authblk}
\usepackage{hyperref}
\hypersetup{hidelinks}
\usepackage{orcidlink}

\setlist{nosep,leftmargin=*}

\newcommand{\tokus}{\textunderscore\allowbreak}
\newcommand{\tok}[1]{{\ttfamily\let\_\tokus #1}}
\title{An Optimized Tokenization Method for Turkish\\ Based on Frequency and Morphological Rules}

\author{Mehmet Ali Aytekin\,\orcidlink{0009-0005-4051-7148}}
\author{Asst.\ Prof.\ Erkan Kıymık\,\orcidlink{0000-0002-6383-1878}}
\affil{Department of Electronics and Computer Engineering, Hasan Kalyoncu University, Gaziantep, Türkiye\\
\texttt{m.ali.aytekin@gmail.com}, \texttt{erkan.kiymik@hku.edu.tr}\\
ORCID: 0009-0005-4051-7148 (M.\,A.\ Aytekin), 0000-0002-6383-1878 (E.\ Kıymık)}
\date{}

\begin{document}
\maketitle

\renewcommand{\thefootnote}{}
\footnotetext{This paper is based on the first author's MSc thesis (Hasan Kalyoncu University, 2026), supervised by the second author. An earlier version was presented at the ASPENDOS congress (2026, pp.~348--357). Code: \url{https://github.com/mAliAytekin/AFM-Tokenizer}.}
\renewcommand{\thefootnote}{\arabic{footnote}}

\begin{abstract}
\noindent Tokenization is a critical preprocessing step that directly affects the performance of large language models and natural language processing (NLP) applications. Widely used statistical subword methods such as BPE and WordPiece do not take word structure into account and, in morphologically rich languages such as Turkish, can split words into units with weak semantic integrity. We propose the \emph{AdaptiveFreqMorph Tokenizer} (AFM), a hybrid method that combines frequency-based whole-word preservation, heuristic morphological segmentation (longest-first suffix stripping and rule-based syllabification of the remaining stem), and BPE subword learning with SentencePiece. Frequent words are kept intact, while less frequent words are pre-segmented along suffix and syllable boundaries before subword learning. We compare AFM with four tokenizers (SentencePiece BPE, SentencePiece Unigram, the BERTurk WordPiece tokenizer and TurkishTokenizer) by training the same BiLSTM + multi-head attention classifier on the seven-class TTC4900 news corpus. AFM obtains the highest mean accuracy (89.52\%) and macro-F1 (89.51\%) with a vocabulary of 16{,}000 tokens, half the size of the 32{,}000-token vocabularies of the purely statistical baselines. Its advantage over TurkishTokenizer is small (0.54 points of accuracy), and it comes at the cost of longer token sequences (compression ratio 3.70 vs.\ 5.41--5.99) and a higher unknown-token rate (1.75\%). These results suggest that morphology-aware pre-segmentation is a promising, lightweight option for Turkish tokenization, while the evaluation on a single task and dataset leaves the generality of the gains to be confirmed.
\end{abstract}


%=====================================================================
\section{Introduction}
%=====================================================================

Tokenization converts raw text into the discrete units that a language model maps to numerical representations, and it is therefore one of the most basic steps of an NLP pipeline~\cite{bayram2025siu}. The dominant subword algorithms, Byte-Pair Encoding (BPE)~\cite{sennrich2016}, WordPiece~\cite{schuster2012} and the Unigram language model~\cite{kudo2018}, choose segmentation points purely from corpus statistics. In languages with limited morphology such as English this works well, but in agglutinative languages such as Turkish, a single root can take long chains of derivational and inflectional suffixes, and frequency-driven merges often cut across morpheme boundaries. Word-level vocabularies, on the other hand, grow very quickly and leave many rare forms out of the vocabulary, while character-level models produce very long sequences~\cite{altinok2026}.

In this paper we present the \emph{AdaptiveFreqMorph Tokenizer} (AFM), a hybrid tokenizer that inserts a lightweight, rule-based morphological pre-segmentation step in front of standard BPE training. AFM (i)~keeps the most frequent words whole, (ii)~strips known Turkish suffixes from the end of the remaining words, (iii)~splits the remaining stem into syllables following the Turkish (C)V(C)(C) syllable template, and (iv)~merges short fragments again to avoid over-segmentation. The resulting space-separated corpus is then given to SentencePiece BPE. Unlike earlier hybrid approaches, AFM does not require an external morphological analyzer or a root lexicon.

Our contributions are:
\begin{itemize}
  \item a hybrid, analyzer-free tokenization pipeline for Turkish that combines frequency-based word preservation, suffix stripping, syllabification and BPE, with all thresholds exposed as hyperparameters;
  \item a controlled comparison with four tokenizers using an identical classifier and data split on TTC4900, reporting both downstream metrics and intrinsic tokenization metrics (fertility, compression ratio, unknown-token rate);
  \item a discussion of the trade-offs and limitations of the approach, including vocabulary-size differences, sequence length and unknown-token rate.
\end{itemize}

%=====================================================================
\section{Related Work}
%=====================================================================

\paragraph{Statistical subword tokenization.}
BPE builds a subword vocabulary by iteratively merging the most frequent pair of adjacent symbols in the corpus~\cite{sennrich2016}. WordPiece follows a similar strategy but selects the merge that most increases the likelihood of the training data under a language model~\cite{schuster2012}. Kudo~\cite{kudo2018} proposed segmentation based on a Unigram language model, and Kudo and Richardson~\cite{kudo2018sp} released SentencePiece, a language-independent toolkit that implements both BPE and Unigram on raw text. These methods largely solve the out-of-vocabulary (OOV) problem, but because they ignore linguistic structure, for Turkish they produce fragments that cross morpheme boundaries~\cite{altinok2026}. Pretrained models such as BERT~\cite{devlin2019} and BERTurk~\cite{schweter2020} inherit this behaviour from their tokenizers.

\paragraph{Tokenization for Turkish.}
Toraman et al.~\cite{toraman2023} compared tokenizers at five levels of granularity on Turkish and showed that a morphology-level tokenizer is competitive with BPE and WordPiece. Kaya and Tantuğ~\cite{kaya2024} reported that Turkish words are split into about 2.5 times more subwords than English words and studied the effect of vocabulary size and morphological tagging. Altınok~\cite{altinok2026} analysed the interaction between tokenizer training-corpus size, vocabulary size and morphology at scale and proposed morphology-aware evaluation metrics. Bayram et al.~\cite{bayram2025standards} introduced metrics such as token purity and the percentage of language-specific tokens (\%TR) and found that higher \%TR correlates with downstream performance. Erkaya and Güngör~\cite{erkaya2023} analysed subword tokenizers for Turkish in detail.

\paragraph{Hybrid morphological tokenizers.}
TurkishTokenizer~\cite{bayram2025tokens} segments words using fixed root and suffix dictionaries, maps phonological variants of a suffix (e.g., \tok{-lar}/\tok{-ler}) to a shared token identifier, and uses BPE for out-of-vocabulary segments. AFM differs from TurkishTokenizer and from the analyzer-based approach of Kaya and Tantuğ~\cite{kaya2024} in that it relies only on a small suffix list and the Turkish syllable structure, without a morphological analyzer or root lexicon, and leaves the final vocabulary to BPE.

%=====================================================================
\section{Method}
%=====================================================================

\subsection{Overview}

\begin{figure}[t]
\centering
\begin{tikzpicture}[
  node distance=5mm and 9mm,
  box/.style={draw, rounded corners=2pt, align=center, font=\small, minimum height=8mm, text width=33mm, fill=gray!6},
  hl/.style={box, fill=blue!8},
  arr/.style={-{Latex[length=2mm]}, semithick}]
  \node[box] (raw) {Training text};
  \node[box, below left=of raw, xshift=10mm] (freq) {Count word\\frequencies};
  \node[box, below=of freq] (prot) {Protected list:\\top-$N$, freq.\ $\ge f_{\min}$};
  \node[box, below right=of raw, xshift=-10mm] (norm) {Normalise and\\split into words};
  \node[hl, below=of norm] (seg) {Morphological\\pre-segmentation\\(Alg.~\ref{alg:afm})};
  \node[box, below=of seg] (corp) {Space-separated\\intermediate corpus};
  \node[box, below=of corp] (sp) {SentencePiece BPE\\($|V|=16{,}000$)};
  \node[box, right=of seg, text width=24mm] (suf) {Turkish suffix list};
  \draw[arr] (raw) -| (freq);
  \draw[arr] (raw) -| (norm);
  \draw[arr] (freq) -- (prot);
  \draw[arr] (norm) -- (seg);
  \draw[arr] (prot.east) -- node[above,font=\scriptsize,align=center]{protected words\\are not split} (prot.east -| seg.west);
  \draw[arr] (suf) -- (seg);
  \draw[arr] (seg) -- (corp);
  \draw[arr] (corp) -- (sp);
\end{tikzpicture}
\caption{Overall flow of the AFM tokenizer.}
\label{fig:pipeline}
\end{figure}
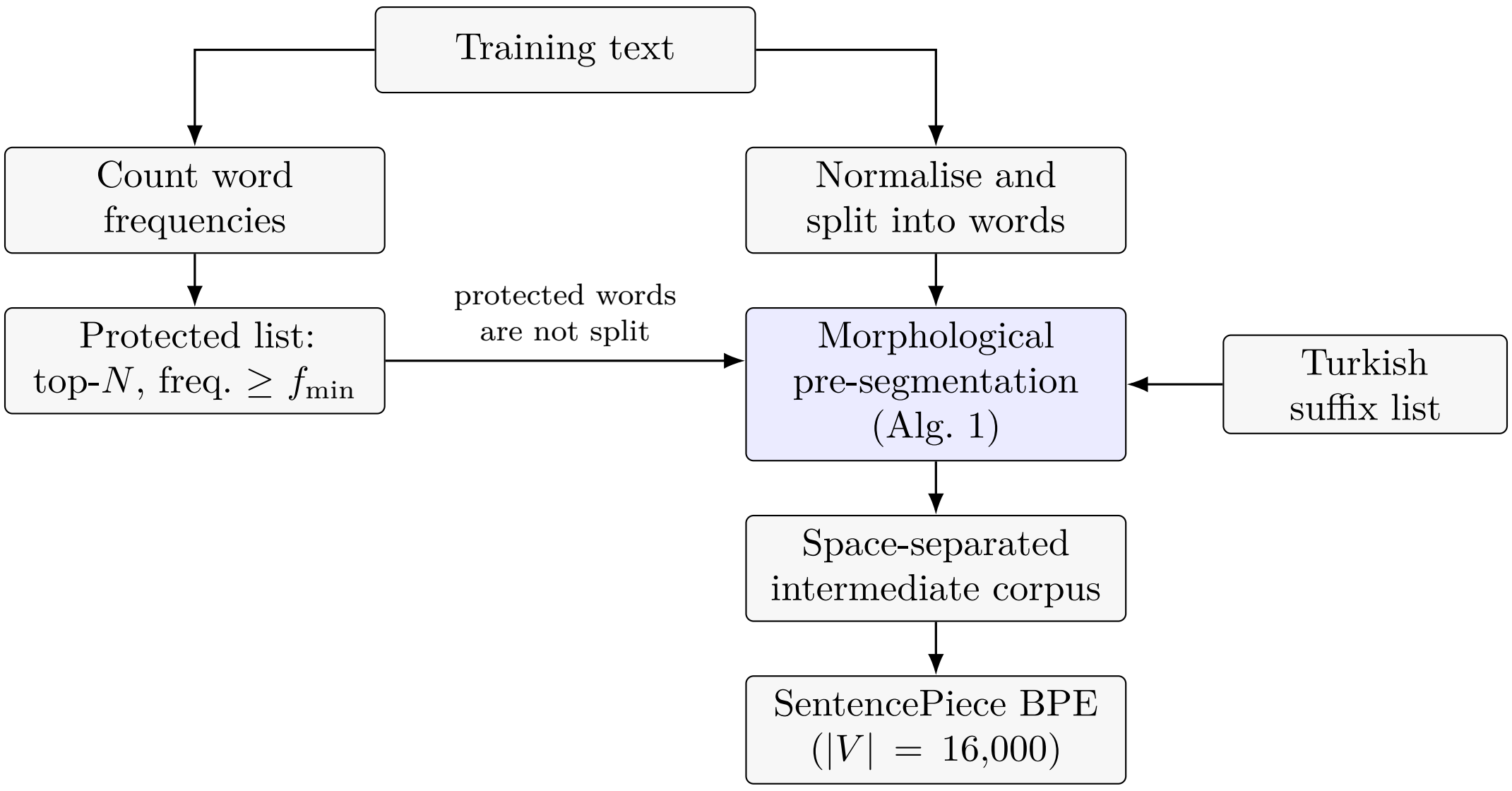

AFM is a preprocessing layer placed in front of SentencePiece training (Figure~\ref{fig:pipeline}). The steps are:
\begin{enumerate}
  \item \textbf{Normalisation.} Text is lower-cased and Unicode-normalised (NFC); leading and trailing punctuation is separated from each word and kept as independent units.
  \item \textbf{Frequency-based preservation.} Word frequencies are counted on the training corpus, considering only purely alphabetic words. Among the $N$ most frequent words (\tok{preserve\_top\_n\_words}), those occurring at least $f_{\min}$ times (\tok{min\_freq\_to\_preserve}) are added to a protected list and are never split.
  \item \textbf{Morphological pre-segmentation.} Every other word that is long enough (\tok{min\_length\_to\_split}) is segmented by suffix stripping (Section~\ref{sec:suffix}), syllabification of the remaining stem (Section~\ref{sec:syll}) and smart merging (Section~\ref{sec:merge}).
  \item \textbf{Intermediate corpus.} The resulting segments are written to an intermediate corpus with spaces between them.
  \item \textbf{Subword learning.} SentencePiece BPE is trained on this corpus. Because the input is split on whitespace, BPE cannot merge units across the boundaries introduced in step~3.
\end{enumerate}

\subsection{Suffix stripping}\label{sec:suffix}

AFM uses a list of about 250 common Turkish derivational and inflectional suffixes and suffix sequences (available in the code repository). The list is sorted from longest to shortest so that longer suffixes are tried before their shorter substrings. Starting from the end of the word, the first suffix that matches the word ending is removed if the remaining part is at least \tok{min\_root\_length\_after\_suffix\_removal} characters long; the procedure is then repeated on the remainder. It stops when no further suffix matches or when \tok{max\_suffix\_chain\_length} suffixes have been removed. What remains is treated as the stem.

\subsection{Syllabification of the stem}\label{sec:syll}

The Turkish syllable has the template (C)V(C)(C), where V is an obligatory vowel and C a consonant~\cite{tdk}. Stems of at least \tok{min\_segment\_length} characters are split into syllables by locating the vowels and counting the number $n$ of consonants between two consecutive vowels: if $n \le 1$, the consonant goes to the next syllable (V|CV); if $n = 2$, the consonants are shared (VC|CV); if $n \ge 3$, the coda takes at most two consonants (VCC|CV). This prevents stems from being broken into arbitrary or character-level fragments.

\subsection{Smart merging}\label{sec:merge}

Syllabification alone produces many short pieces. AFM therefore scans the syllables from left to right with a buffer and appends a syllable to the previous piece if (a)~the number of syllables already merged into the buffer is below \tok{max\_segments\_count\_to\_merge} and (b)~the syllable is shorter than \tok{max\_segment\_length\_to\_merge} characters \emph{or} appears in the suffix list. Otherwise the buffer is emitted and a new piece starts. Algorithm~\ref{alg:afm} summarises the full pre-segmentation of a word.

\begin{algorithm}[t]
\caption{AFM pre-segmentation of a single word $w$}\label{alg:afm}
\small
\begin{algorithmic}[1]
\Require suffix list $S$ (sorted longest first), protected list $P$, hyperparameters (Table~\ref{tab:hparams})
\State separate leading/trailing punctuation of $w$; let $c$ be the core
\If{$c \in P$ \textbf{or} $|c| <$ \tok{min\_length\_to\_split}} \Return $[c]$ \EndIf
\State $r \gets c$;\; $\mathit{suf} \gets [\,]$ \Comment{suffix stripping}
\While{$|\mathit{suf}| <$ \tok{max\_suffix\_chain\_length}}
  \State find the first $s \in S$ such that $r$ ends with $s$ and $|r|-|s| \ge$ \tok{min\_root\_length\_after\_suffix\_removal}
  \If{no such $s$} \textbf{break} \EndIf
  \State $r \gets r$ without $s$;\; prepend $s$ to $\mathit{suf}$
\EndWhile
\If{$|r| \ge$ \tok{min\_segment\_length}} $\mathit{syl} \gets$ \Call{Syllabify}{$r$} \Else\ $\mathit{syl} \gets [r]$ \EndIf
\State $\mathit{out} \gets [\,]$;\; $b \gets \mathit{syl}[0]$;\; $k \gets 1$ \Comment{smart merging}
\For{each $x$ in $\mathit{syl}[1{:}]$}
  \If{$k <$ \tok{max\_segments\_count\_to\_merge} \textbf{and} ($|x| <$ \tok{max\_segment\_length\_to\_merge} \textbf{or} $x \in S$)}
    \State $b \gets b \,\|\, x$;\; $k \gets k+1$
  \Else
    \State append $b$ to $\mathit{out}$;\; $b \gets x$;\; $k \gets 1$
  \EndIf
\EndFor
\State append $b$ to $\mathit{out}$
\State \Return punctuation $+\ \mathit{out} + \mathit{suf}$
\end{algorithmic}
\end{algorithm}

\subsection{Hyperparameters}

AFM is controlled by three groups of hyperparameters (Table~\ref{tab:hparams}). \emph{Basic} parameters set the vocabulary size, the whole-word preservation thresholds and the SentencePiece model type. \emph{Segmentation} parameters set the minimum word and stem lengths for splitting and syllabification, and the limits of smart merging. \emph{Morphological} parameters set the minimum stem length after suffix removal and the maximum number of suffixes that can be stripped.

The basic parameters were chosen by a small grid search over $|V| \in \{10\text{k}, 12\text{k}, 14\text{k}, 16\text{k}, 20\text{k}\}$, $N \in \{250, 500, 750\}$, $f_{\min} \in \{50, 75, 100\}$ and model type $\in \{\text{BPE}, \text{Unigram}\}$, using quick runs on subsets of 500--1{,}000 documents. The vocabulary size was intentionally kept below that of the baselines, since a small vocabulary is one of the goals of the method. The remaining parameters were set manually.

\begin{table}[t]
\centering
\caption{AFM hyperparameters used in the experiments.}
\label{tab:hparams}
\small
\begin{tabularx}{\linewidth}{@{}l X r@{}}
\toprule
Parameter & Description & Value\\
\midrule
\multicolumn{3}{@{}l}{\emph{Basic}}\\
\tok{vocab\_size} & target vocabulary size & 16{,}000\\
\tok{preserve\_top\_n\_words} & candidate pool of most frequent words ($N$) & 500\\
\tok{min\_freq\_to\_preserve} & minimum frequency to keep a word whole ($f_{\min}$) & 75\\
\tok{model\_type} & SentencePiece algorithm & BPE\\
\midrule
\multicolumn{3}{@{}l}{\emph{Segmentation}}\\
\tok{min\_length\_to\_split} & minimum word length for splitting & 3\\
\tok{min\_segment\_length} & minimum stem length for syllabification & 4\\
\tok{max\_segments\_count\_to\_merge} & maximum syllables merged into one piece & 3\\
\tok{max\_segment\_length\_to\_merge} & syllables shorter than this may be merged & 5\\
\midrule
\multicolumn{3}{@{}l}{\emph{Morphological}}\\
\tok{min\_root\_length\_after\_suffix\_removal} & minimum stem length after stripping & 3\\
\tok{max\_suffix\_chain\_length} & maximum number of stripped suffixes & 4\\
\bottomrule
\end{tabularx}
\end{table}

\subsection{SentencePiece training}

The intermediate corpus is used to train a SentencePiece BPE model with \tok{split\_by\_whitespace=True}, so that the boundaries produced by pre-segmentation are preserved. We use \tok{character\_coverage=0.995} and \tok{byte\_fallback=False}, so characters outside the covered set are mapped to \tok{<unk>}; fixed special-token ids (\tok{pad}=0, \tok{unk}=1, \tok{bos}=2, \tok{eos}=3) and \tok{shuffle\_input\_sentence=False} keep training deterministic. BPE was preferred over Unigram because it trains faster and produces a deterministic segmentation, which makes experiments easier to reproduce.

%=====================================================================
\section{Experimental Setup}
%=====================================================================

\subsection{Dataset}

We use TTC4900~\cite{yildirim2018}, a Turkish news corpus with 4{,}900 documents evenly distributed over seven categories (economy, culture--arts, health, politics, sports, technology and world; 700 documents each). The data are split with stratification into 70\% training (3{,}430 documents), 15\% validation (735) and 15\% test (735). The validation set is used only for early stopping; all reported scores are on the test set.

\subsection{Compared tokenizers}

We compare AFM with SentencePiece BPE (SP-BPE) and SentencePiece Unigram (SP-Unigram), both with $|V|=32{,}000$; the WordPiece tokenizer of BERTurk~\cite{schweter2020} ($|V|=32{,}000$); and TurkishTokenizer~\cite{bayram2025tokens} ($|V|=16{,}300$). Only the tokenizers differ: all of them feed the same classifier trained from scratch, with the same data split and training settings.

\subsection{Classifier}

To isolate the effect of tokenization we use a classifier trained from scratch rather than a pretrained Transformer. Token ids (maximum length 512) are embedded in 256 dimensions, followed by dropout, a two-layer bidirectional LSTM (128 units per direction), eight-head self-attention~\cite{vaswani2017} with padding mask, as in attention-based BiLSTM classifiers~\cite{zhou2016}, a residual connection with layer normalisation, masked mean pooling, a second layer normalisation, and a feed-forward head ($256 \to 128 \to 64 \to 7$, ReLU). The dropout rate is 0.35 throughout. The model is trained with focal loss~\cite{lin2017} and batch size 16 for at most 15 epochs, with early stopping on validation loss (patience 4, minimum improvement 0.005); in practice all runs stopped between epochs 9 and 13. Training used mixed precision (BF16) on an NVIDIA A100 (40\,GB) GPU in Google Colab, with PyTorch 2.11, SentencePiece 0.2.2, Transformers 5.13.1 and turkish\_tokenizer 1.0.4.

Since the embedding matrix is the only part of the classifier that depends on the tokenizer, the vocabulary size determines the model size: with 1{,}096{,}327 tokenizer-independent parameters, the classifier has 5.19\,M parameters with AFM, 5.27\,M with TurkishTokenizer and 9.29\,M with the 32k-vocabulary tokenizers.

\subsection{Metrics}

We report accuracy and macro-F1 (the unweighted mean of per-class F1 scores). For the tokenizers we report \emph{fertility} (tokens per word; values close to 1 mean words are kept whole)~\cite{rust2021}, \emph{compression ratio} (characters per token; higher means shorter sequences) and \emph{UNK rate} (proportion of \tok{<unk>} tokens among all tokens).
All experiments were run five times with random seed 42, and we report the mean of the five runs.

%=====================================================================
\section{Results}
%=====================================================================

\subsection{Classification performance}

Table~\ref{tab:cls} shows that AFM obtains the highest mean accuracy (89.52\%) and macro-F1 (89.51\%), followed by TurkishTokenizer (88.98\% / 89.07\%). The two morphology-aware tokenizers outperform the three purely statistical ones, among which BERTurk performs best and SP-BPE worst (86.94\% / 87.01\%). AFM achieves this with half the vocabulary of the 32k-token baselines.

The margins should be read with care. The test set contains 735 documents, so the 0.54-point accuracy gap between AFM and TurkishTokenizer corresponds to about four documents, and the 2.58-point gap to SP-BPE to about nineteen documents. Because all runs used the same seed, we do not report a variance across seeds or a significance test.

\begin{table}[t]
\centering
\caption{Classification results on the TTC4900 test set (mean of five runs). Parameters: total trainable parameters of the classifier.}
\label{tab:cls}
\small
\begin{tabular}{@{}l r r r r@{}}
\toprule
Tokenizer & $|V|$ & Parameters & Accuracy & Macro-F1\\
\midrule
AFM (ours) & 16{,}000 & 5.19\,M & \textbf{0.8952} & \textbf{0.8951}\\
TurkishTokenizer & 16{,}300 & 5.27\,M & 0.8898 & 0.8907\\
BERTurk (WordPiece) & 32{,}000 & 9.29\,M & 0.8789 & 0.8792\\
SP-Unigram & 32{,}000 & 9.29\,M & 0.8762 & 0.8768\\
SP-BPE & 32{,}000 & 9.29\,M & 0.8694 & 0.8701\\
\bottomrule
\end{tabular}
\end{table}

\subsection{Tokenization metrics}

Table~\ref{tab:tok} shows the intrinsic metrics. AFM and TurkishTokenizer have almost the same fertility (1.85 and 1.84 tokens per word), clearly higher than the statistical tokenizers (1.23--1.36). Accordingly, AFM has the lowest compression ratio (3.70 characters per token), so it produces the longest sequences; the 32k statistical tokenizers compress text best (5.41--5.99). AFM also has the highest UNK rate (1.75\%). We attribute this to \tok{byte\_fallback=False} with \tok{character\_coverage=0.995}: rare characters (e.g., in foreign names or symbols) are mapped to \tok{<unk>}.

These results show that neither high compression nor a zero UNK rate alone predicts downstream performance in this setting: the tokenizer with the longest sequences and the most unknown tokens obtained the best classification scores. A likely explanation is that the extra segments of AFM tend to align with suffix boundaries, so that recurring morphemes share embeddings across word forms. With a maximum length of 512 tokens, however, longer sequences also mean that more of a long document may be truncated, and they increase the cost of training: classifier training took 147.2\,s with AFM, compared with 70.8\,s (SP-Unigram) to 127.2\,s (BERTurk) for the other tokenizers.

\begin{table}[t]
\centering
\caption{Tokenization metrics and classifier training time.}
\label{tab:tok}
\small
\begin{tabular}{@{}l r r r r@{}}
\toprule
Tokenizer & Fertility $\downarrow$ & Compression $\uparrow$ & UNK rate $\downarrow$ & Training time (s)\\
\midrule
AFM (ours) & 1.85 & 3.70 & 0.0175 & 147.2\\
TurkishTokenizer & 1.84 & 3.98 & 0.0000 & 85.7\\
BERTurk (WordPiece) & 1.36 & 5.41 & 0.0000 & 127.2\\
SP-Unigram & 1.34 & 5.47 & 0.0026 & 70.8\\
SP-BPE & 1.23 & 5.99 & 0.0029 & 113.9\\
\bottomrule
\end{tabular}
\end{table}

\subsection{Qualitative examples}

Table~\ref{tab:examples} shows how the five tokenizers segment three long, morphologically complex words. AFM separates frequent suffixes such as \tok{leş}, \tok{ler}/\tok{leri} and the ablative \tok{den} in all three words, whereas SP-BPE and SP-Unigram often keep long suffix chains such as \tok{lerimizden} or \tok{lerinizde}+\tok{n} together or split them at non-morphemic points. It also shows typical errors of the heuristic: the stem \tok{parlamenter} is split as \tok{parlamen}+\tok{ter} because \tok{ter} is a syllable, and in \tok{değerlendirmelerinizden} the plural is split as \tok{mel}+\tok{er}. TurkishTokenizer outputs the normalised suffix forms \tok{lar} and \tok{dan} for \tok{ler} and \tok{den}, which is a design choice of that tokenizer (shared ids for phonological variants).

\begin{table}[t]
\centering
\caption{Segmentation of three morphologically complex words (``\textunderscore'' / ``\#\#'' mark word-initial and continuation pieces).}
\label{tab:examples}
\footnotesize
\setlength{\tabcolsep}{4pt}
\begin{tabularx}{\linewidth}{@{}l X@{}}
\toprule
\multicolumn{2}{@{}l}{\textbf{küreselleşebileceklerimizden} (`from those of us who will be able to globalise')}\\
AFM & \tok{\textunderscore{}küre | sel | leş | ebil | e | cek | leri | mi | z | den}\\
SP-Unigram & \tok{\textunderscore{}küresel | le | ş | ebilecek | lerimizde | n}\\
SP-BPE & \tok{\textunderscore{}küresel | leş | ebilecek | lerimizden}\\
TurkishTokenizer & \tok{küreselleş | ebi | l | acak | lar | imiz | dan}\\
BERTurk & \tok{küresel | \#\#leş | \#\#ebilecekleri | \#\#mi | \#\#z | \#\#den}\\
\midrule
\multicolumn{2}{@{}l}{\textbf{parlamenterleşemeyenlerden} (`from those who cannot become parliamentarians')}\\
AFM & \tok{\textunderscore{}parlamen | ter | leş | eme | yen | ler | den}\\
SP-Unigram & \tok{\textunderscore{}parlamenter | l | eşe | meyen | lerden}\\
SP-BPE & \tok{\textunderscore{}parlamenter | leş | emeyen | lerden}\\
TurkishTokenizer & \tok{parlamenter | laş | eme | yen | lar | dan}\\
BERTurk & \tok{parlamenter | \#\#leş | \#\#emeyen | \#\#lerden}\\
\midrule
\multicolumn{2}{@{}l}{\textbf{değerlendirmelerinizden} (`from your evaluations')}\\
AFM & \tok{\textunderscore{}değerlen | dir | mel | er | in | iz | den}\\
SP-Unigram & \tok{\textunderscore{}değerlendirme | lerinizde | n}\\
SP-BPE & \tok{\textunderscore{}değerlendir | melerin | izden}\\
TurkishTokenizer & \tok{değerlend | irme | lar | iniz | dan}\\
BERTurk & \tok{değerlendirmeleri | \#\#ni | \#\#z | \#\#den}\\
\bottomrule
\end{tabularx}
\end{table}

%=====================================================================
\section{Limitations}
%=====================================================================

\begin{itemize}
  \item \textbf{Single task and dataset.} AFM was evaluated only on topic classification of news text (TTC4900). Its behaviour on noisier text (e.g., social media), other domains and other tasks (NER, question answering, generation) is unknown.
  \item \textbf{Single classifier.} We used a BiLSTM + attention model trained from scratch to isolate the effect of tokenization. Whether the gains carry over to pretrained Transformers or large language models has not been tested.
  \item \textbf{Different vocabulary sizes.} The tokenizers have different vocabulary sizes (16k, 16.3k and 32k), which is a potential confound. We did not run an ablation with a fixed vocabulary size.
  \item \textbf{Hyperparameter selection and variance.} The AFM configuration was selected with a small grid search, while the baselines were used with standard settings; since this search was not run on a separate held-out split, the AFM scores may be optimistically biased. All runs used a single seed, so the variance across seeds and the statistical significance of the small differences were not measured.
  \item \textbf{No ablation or intrinsic morphological evaluation.} The individual contributions of preservation, suffix stripping, syllabification and smart merging were not measured, and segmentation quality was not compared with a gold-standard morphological analysis.
  \item \textbf{Heuristic morphology.} Suffix stripping is string matching on a fixed list: vowel harmony and consonant alternations are not modelled, and stems can be split incorrectly (Table~\ref{tab:examples}). Lower-casing uses the default Unicode mapping, which is not Turkish-aware for dotted/dotless \tok{I}/\tok{ı}.
  \item \textbf{Cost.} AFM produces longer sequences and has a higher UNK rate than the baselines, and its pre-segmentation adds computation compared with purely statistical tokenizers.
\end{itemize}

%=====================================================================
\section{Conclusion and Future Work}
%=====================================================================

We introduced AFM, a hybrid tokenizer for Turkish that adds frequency-based word preservation, longest-first suffix stripping, rule-based syllabification and smart merging in front of SentencePiece BPE, without needing a morphological analyzer. In text classification on TTC4900 with a fixed BiLSTM + attention classifier, AFM obtained the highest mean accuracy (89.52\%) and macro-F1 (89.51\%) among five tokenizers while using half the vocabulary of the purely statistical baselines, at the cost of a lower compression ratio and a higher UNK rate. Together with the results of TurkishTokenizer, this suggests that morphology-aware segmentation can be more useful for Turkish than higher compression alone.

Future work will:
\begin{itemize}
  \item integrate Turkish phonological rules such as vowel harmony and consonant softening into suffix stripping;
  \item tune the hyperparameters automatically (e.g., with Bayesian optimisation or genetic algorithms) on a separate validation split;
  \item repeat the experiments with multiple seeds and significance tests, at a fixed vocabulary size, and with ablations of each component;
  \item evaluate AFM on other tasks (question answering, machine translation), on Transformer-based models, and on other agglutinative languages such as Finnish, Hungarian and Kazakh;
  \item reduce the preprocessing cost with algorithmic optimisations such as caching and parallel processing.
\end{itemize}

%=====================================================================


\begin{thebibliography}{99}
\small

\bibitem{bayram2025siu}
M.~A. Bayram, A.~A. Fincan, A.~S. Gümüş, S.~Karakaş, B.~Diri, and S.~Yıldırım.
\newblock Tokenization standards and evaluation in natural language processing: A comparative analysis of large language models on {Turkish}.
\newblock In \emph{33rd Signal Processing and Communications Applications Conference (SIU)}. IEEE, 2025.
\newblock doi:10.1109/SIU66497.2025.11112220.

\bibitem{sennrich2016}
R.~Sennrich, B.~Haddow, and A.~Birch.
\newblock Neural machine translation of rare words with subword units.
\newblock In \emph{Proceedings of the 54th Annual Meeting of the Association for Computational Linguistics (ACL)}, pages 1715--1725, 2016.
\newblock doi:10.18653/v1/P16-1162.

\bibitem{schuster2012}
M.~Schuster and K.~Nakajima.
\newblock Japanese and {Korean} voice search.
\newblock In \emph{IEEE International Conference on Acoustics, Speech and Signal Processing (ICASSP)}, pages 5149--5152, 2012.
\newblock doi:10.1109/ICASSP.2012.6289079.

\bibitem{kudo2018}
T.~Kudo.
\newblock Subword regularization: Improving neural network translation models with multiple subword candidates.
\newblock In \emph{Proceedings of the 56th Annual Meeting of the Association for Computational Linguistics (ACL)}, pages 66--75, 2018.
\newblock doi:10.18653/v1/P18-1007.

\bibitem{kudo2018sp}
T.~Kudo and J.~Richardson.
\newblock {SentencePiece}: A simple and language independent subword tokenizer and detokenizer for neural text processing.
\newblock In \emph{Proceedings of the 2018 Conference on Empirical Methods in Natural Language Processing: System Demonstrations}, pages 66--71, 2018.
\newblock doi:10.18653/v1/D18-2012.

\bibitem{altinok2026}
D.~Altinok.
\newblock Optimal {Turkish} subword strategies at scale: Systematic evaluation of data, vocabulary, morphology interplay.
\newblock \emph{arXiv preprint arXiv:2602.06942}, 2026.

\bibitem{devlin2019}
J.~Devlin, M.-W. Chang, K.~Lee, and K.~Toutanova.
\newblock {BERT}: Pre-training of deep bidirectional transformers for language understanding.
\newblock In \emph{Proceedings of NAACL-HLT 2019}, pages 4171--4186, 2019.
\newblock doi:10.18653/v1/N19-1423.

\bibitem{schweter2020}
S.~Schweter.
\newblock {BERTurk} -- {BERT} models for {Turkish}.
\newblock Zenodo, 2020.
\newblock doi:10.5281/zenodo.3770924.

\bibitem{toraman2023}
C.~Toraman, E.~H. Yilmaz, F.~Şahinuç, and O.~Ozcelik.
\newblock Impact of tokenization on language models: An analysis for {Turkish}.
\newblock \emph{ACM Transactions on Asian and Low-Resource Language Information Processing}, 22(4), 2023.
\newblock doi:10.1145/3578707.

\bibitem{kaya2024}
Y.~B. Kaya and A.~C. Tantuğ.
\newblock Effect of tokenization granularity for {Turkish} large language models.
\newblock \emph{Intelligent Systems with Applications}, 21:200335, 2024.
\newblock doi:10.1016/j.iswa.2024.200335.

\bibitem{bayram2025standards}
M.~A. Bayram, A.~A. Fincan, A.~S. Gümüş, S.~Karakaş, B.~Diri, and S.~Yıldırım.
\newblock Tokenization standards for linguistic integrity: {Turkish} as a benchmark.
\newblock \emph{arXiv preprint arXiv:2502.07057}, 2025.

\bibitem{erkaya2023}
E.~Erkaya and T.~Güngör.
\newblock Analysis of subword tokenization approaches for {Turkish} language.
\newblock In \emph{31st Signal Processing and Communications Applications Conference (SIU)}, pages 1--4. IEEE, 2023.
\newblock doi:10.1109/SIU59756.2023.10223973.

\bibitem{bayram2025tokens}
M.~A. Bayram, A.~A. Fincan, A.~S. Gümüş, S.~Karakaş, B.~Diri, S.~Yıldırım, and D.~Çelik.
\newblock Tokens with meaning: A hybrid tokenization approach for {Turkish}.
\newblock \emph{arXiv preprint arXiv:2508.14292v2}, 2026.

\bibitem{tdk}
Türk Dil Kurumu.
\newblock Hece yapısı ve satır sonunda kelimelerin bölünmesi.
\newblock \url{https://tdk.gov.tr/icerik/yazim-kurallari/hece-yapisi-ve-satir-sonunda-kelimelerin-bolunmesi/}. Accessed: 2026-12-13.

\bibitem{yildirim2018}
S.~Yıldırım and T.~Yıldız.
\newblock A comparative analysis of text classification for {Turkish} language.
\newblock \emph{Pamukkale University Journal of Engineering Sciences}, 24(5):879--886, 2018.
\newblock doi:10.5505/pajes.2018.15931.

\bibitem{zhou2016}
P.~Zhou, W.~Shi, J.~Tian, Z.~Qi, B.~Li, H.~Hao, and B.~Xu.
\newblock Attention-based bidirectional long short-term memory networks for relation classification.
\newblock In \emph{Proceedings of the 54th Annual Meeting of the Association for Computational Linguistics (ACL), Volume 2: Short Papers}, pages 207--212, 2016.
\newblock doi:10.18653/v1/P16-2034.

\bibitem{vaswani2017}
A.~Vaswani, N.~Shazeer, N.~Parmar, J.~Uszkoreit, L.~Jones, A.~N. Gomez, {\L}.~Kaiser, and I.~Polosukhin.
\newblock Attention is all you need.
\newblock In \emph{Advances in Neural Information Processing Systems 30 (NIPS 2017)}, pages 5998--6008, 2017.

\bibitem{lin2017}
T.-Y. Lin, P.~Goyal, R.~Girshick, K.~He, and P.~Dollár.
\newblock Focal loss for dense object detection.
\newblock In \emph{Proceedings of the IEEE International Conference on Computer Vision (ICCV)}, pages 2980--2988, 2017.

\bibitem{rust2021}
P.~Rust, J.~Pfeiffer, I.~Vuli\'{c}, S.~Ruder, and I.~Gurevych.
\newblock How good is your tokenizer? {On} the monolingual performance of multilingual language models.
\newblock In \emph{Proceedings of ACL-IJCNLP 2021 (Volume 1: Long Papers)}, pages 3118--3135, 2021.
\newblock doi:10.18653/v1/2021.acl-long.243.

\end{thebibliography}
\end{document}